\documentclass{article} 
\usepackage{iclr2027_conference,times}

\usepackage{url}
\usepackage{booktabs}
\usepackage{amsmath,amssymb,amsfonts}
\usepackage[final]{graphicx}
\graphicspath{{./}{scs_original/}{scs_added/}}
\usepackage{algorithm}
\usepackage{algorithmic}
\usepackage{xcolor}
\usepackage{xspace}
\usepackage{hyperref}
\usepackage{tikz}
\usepackage{microtype}
\hypersetup{hidelinks,
  pdftitle={Structured Category-wise Selective On-Policy Distillation},
  pdfauthor={Yuhan Liu, Lichao Ni, Shuaishuai Zu, Cen Yan, Pengfei Li, Guanghuan Fang, Jingyuan Zou}}
\title{Structured Category-wise\\Selective On-Policy Distillation}
\author{Yuhan Liu$^{1,*}$ \quad Lichao Ni$^{2}$ \quad Shuaishuai Zu$^{3}$ \quad Cen Yan$^{1}$\\[3pt]
\bfseries Pengfei Li$^{1}$ \quad Guanghuan Fang$^{1}$ \quad Jingyuan Zou$^{1}$\\[5pt]
\normalfont\small $^{1}$Huawei Technologies Co., Ltd. \qquad $^{2}$Tsinghua University\\
\normalfont\small $^{3}$Renmin University of China\\[2pt]
\normalfont\small $^{*}$Corresponding author: Yuhan Liu}
\iclrfinalcopy
\begin{document}
\maketitle
\lhead{Structured Category-wise Selective On-Policy Distillation}
\raggedbottom

\begin{abstract}
On-policy distillation (OPD) aligns teacher and student predictions on student-generated prefixes. Token-level objectives couple two decisions: how much probability to assign to a semantic category and how to distribute that probability among tokens within the category. We find that reducing within-category disagreement can worsen category alignment. We propose Structured Category-wise Selective On-Policy Distillation (SCS-OPD), which uses category alignment for the main update. For each auxiliary pack, we compare two trial updates from identical model parameters and optimizer states. We retain the within-category residual only when adding it lowers the post-update category loss relative to the category-only trial. Across three training seeds, SCS-OPD achieves higher mean accuracy than both Reverse-KL OPD and EOPD on all four mathematical reasoning benchmarks (AIME24, AIME25, AMC23, and MATH500). On Qwen3, gains range from 0.4 to 2.8 percentage points over Reverse-KL OPD and from 0.7 to 3.2 points over EOPD. Compared with including every residual, selective gating yields higher mean accuracy in 15 of 16 benchmark--grouping comparisons and all 20 benchmark--weight comparisons. The trials and auxiliary update add 15.5\% to the time required for rollout and the main update.

\end{abstract}

\section{Introduction}
\label{sec:intro}

On-policy distillation (OPD) reduces the mismatch between training and deployment by evaluating teacher supervision on prefixes generated by the student itself~\citep{agarwal2024onpolicydistillationlanguagemodels}. This addresses a central limitation of distillation on fixed trajectories: at inference time, a student conditions on its own history, so supervision obtained only on externally supplied prefixes may not reflect the states the student actually visits. Existing OPD methods have therefore focused on trajectory construction, divergence choice, uncertainty, and token-level weighting~\citep{gu2024minillm,ko2024distillm,jin2026entropyawareonpolicydistillationlanguage}. A separate issue is the \emph{granularity} of the supervision. Standard token-level divergence treats distinct vocabulary items as distinct outcomes even when several candidates represent closely related realizations of the same local semantic choice. Consequently, token-level alignment mixes two effects: matching how much probability mass the teacher and student assign to a semantic category, and matching how that mass is distributed among realizations inside the category. The latter can contain useful fine-grained teacher information, but it can also redirect the local optimization signal even when the category-level choice is preserved.

We study this interaction directly. At each student-generated prefix, we construct local semantic categories over the teacher candidate support and decompose normalized candidate-level reverse KL into a category-level term $F$ and an intra-category conditional term. We use a detached residual $R$ to represent within-category supervision while removing the explicit derivative through category weights. The chain-rule decomposition also makes the coupling explicit: candidate-level reverse KL combines category allocation with conditional fitting difficulty, motivating separate treatment of the two levels. SCS-OPD therefore uses category alignment for the main rollout update and handles intra-category supervision in a separate auxiliary stage. The key selection mechanism is an optimizer-matched finite-step comparison. From the same model parameters and persistent auxiliary AdamW state, SCS-OPD compares an $F+\beta R$ trial with an $F$-only trial and retains $R$ only when its inclusion yields a lower post-update category loss. This measures the incremental effect of intra-category supervision after the actual optimizer step rather than relying only on a gradient-level proxy. Our contributions are threefold:
\begin{itemize}

    \item {We introduce SCS-OPD, which uses category alignment for the main update and retains a within-category residual only when an optimizer-matched trial lowers the category loss relative to a category-only trial. On Qwen3, it improves three-seed mean accuracy over Reverse-KL and EOPD on all four mathematics benchmarks, with 15.5\% additional training time over rollout and the main update. We also compare with Reverse-KL under a matched training-time budget.}

    \item {We compare selective gating with uniform residual supervision across four grouping rules and five residual weights. Selection improves mean accuracy in 15 of 16 grouping comparisons and all 20 weight comparisons.}

    \item We analyze why selection is needed. A chain-rule decomposition separates category allocation from conditional fitting, and category-preserving interventions and local update probes show that within-category preferences can redirect token-level objectives and gradients, while residual-reducing updates can either support or interfere with category alignment.
\end{itemize}

\section{Related Work}
\label{sec:related_work}

OPD methods adapt student-generated trajectories and divergence objectives~\citep{agarwal2024onpolicydistillationlanguagemodels,gu2024minillm,ko2024distillm}, or allocate supervision through uncertainty~\citep{jin2026entropyawareonpolicydistillationlanguage}. SCS-OPD instead controls the within-category component of supervision at a given context. Semantic Entropy, CCP, and STC aggregate semantically related outcomes for uncertainty estimation~\citep{kuhn2023semantic,fadeeva-etal-2024-fact,cao-etal-2026-semantic}; DKD separates components of a distillation objective~\citep{zhao2022decoupled}. Our focus is the optimization interaction between category masses and within-category distributions. Gradient-similarity weighting, PCGrad, and ATTITTUD assess or modify auxiliary updates to reduce interference~\citep{du2018adapting,yu2020gradient,dery2021auxiliary}. We compare category-only and category-plus-residual updates after matched optimizer steps. Appendix~\ref{app:extended_related_work} gives the broader literature discussion.

\section{Preliminaries}
\label{sec:preliminaries}

Let $\pi_\theta$ be the student and $\pi_T$ the frozen teacher, sharing a tokenizer and vocabulary. OPD minimizes $\mathbb{E}_{s\sim d_{\bar\theta}}[\mathcal D(\pi_T(\cdot\mid s),\pi_\theta(\cdot\mid s))]$ on student-generated prefixes, holding the rollout distribution fixed during each update. At a fixed prefix, $p_v$ and $q_v$ denote student and teacher probabilities. Reverse KL is $\sum_v p_v\log(p_v/q_v)$ and forward KL is $\sum_v q_v\log(q_v/p_v)$. Neither encodes semantic equivalence between vocabulary items. Both are baselines; Appendix~\ref{app:opd_background} provides the full definitions.

\section{Method}
\label{sec:method}

\begin{figure}[!htbp]
\centering
\includegraphics[draft=false,width=\linewidth]{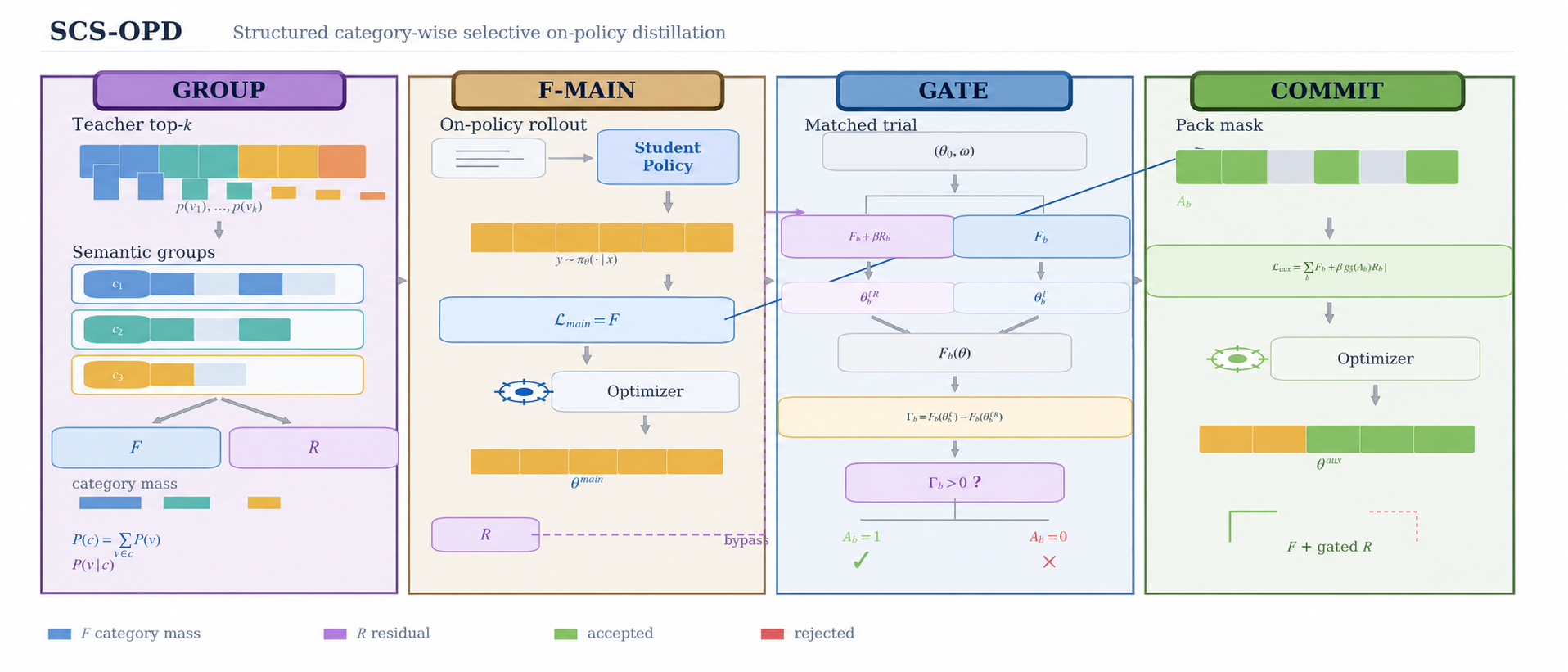}
\caption{One iteration of SCS-OPD. The main update uses only category alignment. Two matched AdamW trials measure the effect of adding each residual. The joint update uses all category losses and only the accepted residuals.}
\label{fig:scs_overview}
\end{figure}

We introduce \emph{Structured Category-wise Selective On-Policy Distillation} (SCS-OPD). The method separates two decisions: \emph{which semantic category should receive probability mass}, and \emph{how probability should be distributed among candidate realizations within that category}. Category-level alignment drives the main on-policy update. Intra-category supervision enters a separate auxiliary stage only when an optimizer-matched finite-step trial indicates a better category-level outcome than an otherwise identical update without that supervision. {In Figure~\ref{fig:scs_overview}, we trace one iteration from token grouping to the joint auxiliary update.}

\subsection{Constructing Semantic Categories}
\label{sec:scs_grouping}

Let $\pi_\theta$ and $\pi_T$ denote the student and frozen teacher,
which share a tokenizer and vocabulary. Following on-policy
distillation~\citep{agarwal2024onpolicydistillationlanguagemodels},
we evaluate both models at prefixes generated by the student.
At a prefix $s$, let $\mathcal{S}_s=\{k_1,\ldots,k_K\}$ be the
teacher's top-$K$ token support. Define
\begin{equation}
\begin{aligned}
p_i&=\pi_\theta(k_i\mid s), & Z_p&=\sum_{i=1}^{K}p_i,\\
q_i&=\pi_T(k_i\mid s),      & Z_q&=\sum_{i=1}^{K}q_i.
\end{aligned}
\label{eq:scs_support}
\end{equation}
These are vocabulary probabilities restricted to a shared support;
they need not sum to one. We retain $Z_p$ and $Z_q$ explicitly to
distinguish probability masses from normalized distributions.
We construct a local partition
$\mathcal{C}_s=\{C_1,\ldots,C_{M_s}\}$ using decoded token forms and
WordNet synsets~\citep{miller1995wordnet}. The grouping is fixed during
differentiation and is treated as a rule-based approximation to semantic
equivalence rather than a perfect contextual equivalence relation.
Exact merge rules, exclusions, and component-size constraints are given in
Appendix~\ref{app:scs_grouping}.
\subsection{Category Alignment and Intra-Category Supervision}
\label{sec:scs_objectives}

For $i\in C_c$, define category masses, normalized category
probabilities, and within-category conditionals:
\begin{equation}
\begin{aligned}
P_c&=\sum_{i\in C_c}p_i, & Q_c&=\sum_{i\in C_c}q_i,\\
\widetilde P_c&=P_c/Z_p, & \widetilde Q_c&=Q_c/Z_q,\\
u_{i\mid c}&=p_i/P_c,   & t_{i\mid c}&=q_i/Q_c.
\end{aligned}
\label{eq:scs_distributions}
\end{equation}
The category-level loss and conditional discrepancy are
\begin{equation}
F=\sum_c\widetilde P_c\log\frac{\widetilde P_c}{\widetilde Q_c},
\qquad
d_c=\sum_{i\in C_c}u_{i\mid c}\log\frac{u_{i\mid c}}{t_{i\mid c}}.
\label{eq:scs_F_d}
\end{equation}
Thus, $F$ is insensitive to redistributions within a category that
preserve its total mass, whereas $d_c$ retains the teacher's
fine-grained preferences within that category.

\paragraph{Why separate the two levels?}
Writing $\bar p_i=p_i/Z_p$ and $\bar q_i=q_i/Z_q$, the chain rule
for relative entropy~\citep{cover2006elements} yields
\begin{equation}
D_{\mathrm{KL}}(\bar p\|\bar q)
=F+\underbrace{\sum_c\widetilde P_c d_c}_{W}.
\label{eq:scs_chain}
\end{equation}
Even with category probabilities held fixed, candidate-level KL
remains sensitive to within-category disagreement, and its weighting
couples conditional fitting difficulty to category allocation. Under a
simple fixed-$d_c$ relaxation, larger within-category discrepancy reduces
the optimal relative mass of that category. This motivates separating the
two objectives; the derivation and closed-form optimum are given in
Appendix~\ref{app:scs_analysis}.

\paragraph{Detached intra-category residual.}
We use the following auxiliary signal:
\begin{equation}
R=\sum_c\operatorname{sg}(P_c)d_c,
\qquad
\nabla_\theta R=\sum_cP_c\nabla_\theta d_c,
\label{eq:scs_R}
\end{equation}
where $\operatorname{sg}$ denotes stop-gradient. Detaching category
weights removes the explicit derivative through their dependence on
$\theta$. Category probabilities can nevertheless change, since
shared model parameters also govern the within-category conditionals.
We therefore select residuals by measuring their effect on $F$.

Further details on the support normalizer, the scalar relation between $R$
and $W$, and the effect of stop-gradient are given in
Appendix~\ref{app:scs_analysis}. Singleton categories contribute zero to
$R$, so intra-category supervision is restricted to multi-candidate
categories.

\subsection{Selecting Residuals with Matched Optimizer Trials}
\label{sec:scs_selector}

Residual selection uses auxiliary training packs
$\mathcal{B}=\{b_1,\ldots,b_B\}$. A pack contains a fixed prefix,
candidate continuations, cached teacher probabilities, and a category
partition. Student continuation log-likelihoods are recomputed and
normalized within each pack, giving losses $F_b$ and $R_b$ by
Equations~\eqref{eq:scs_distributions}--\eqref{eq:scs_R} with $Z_p=1$.
These packs participate in optimization and are distinct from held-out
evaluation data. Their category labels are supplied with the packs;
the rollout token-grouping procedure need not be used to construct
them.

Let $\theta_0$ be the student parameters after the main rollout
update, and let $\omega$ be the persistent auxiliary optimizer state.
We write $\mathsf{U}_{\alpha}(\theta,\omega;L)$ for one AdamW
step~\citep{loshchilov2019decoupled} on $L$, including its state update.
For each pack, we form two temporary branches from the same snapshot:
\begin{equation}
\begin{aligned}
(\theta_b^{FR},\omega_b^{FR})
&=\mathsf{U}_{\alpha}
   (\theta_0,\omega;F_b+\beta R_b),\\
(\theta_b^{F},\omega_b^{F})
&=\mathsf{U}_{\alpha}
   (\theta_0,\omega;F_b),
\end{aligned}
\label{eq:scs_trials}
\end{equation}
where $\beta\geq0$ controls residual strength. Both branches use the
same parameter subset, learning rate, optimizer settings, pack, and
evaluation conditions. The $FR$ branch is evaluated first; all model
parameters and optimizer state, including moments and step counters,
are restored before the $F$ branch and again after it. Trial updates
are never retained as training updates.

The residual's incremental benefit is
\begin{equation}
\begin{aligned}
\Gamma_b
&=\bigl[F_b(\theta_0)-F_b(\theta_b^{FR})\bigr]
 -\bigl[F_b(\theta_0)-F_b(\theta_b^{F})\bigr]\\
&=F_b(\theta_b^{F})-F_b(\theta_b^{FR}),
\qquad
A_b=\mathbf{1}[\Gamma_b>0].
\end{aligned}
\label{eq:scs_gate}
\end{equation}
We retain $R_b$ only when its inclusion yields a strictly lower
post-update category loss than the $F$-only reference. 

\subsection{Full Training Procedure}
\label{sec:scs_training}

At iteration $n$, the student first performs the rollout update using
\begin{equation}
\mathcal{L}_{\mathrm{main}}(\theta;\mathcal{D}_n)
=\frac{\lambda_{\mathrm{distill}}}{|\mathcal{D}_n|}
 \sum_{s\in\mathcal{D}_n}F(\theta;s),
\label{eq:scs_main_loss}
\end{equation}
so $R$ does not enter the main actor backward pass. After residual selection,
the auxiliary stage commits
\begin{equation}
\mathcal{L}_{\mathrm{aux}}(\theta;A)
=\frac{1}{B}\sum_{b\in\mathcal{B}}
 \left[F_b(\theta)+\beta\operatorname{sg}(A_b)R_b(\theta)\right].
\label{eq:scs_aux_loss}
\end{equation}
Thus, training is sequential: category-level alignment drives the rollout
update, and only accepted intra-category residuals enter the auxiliary update.
The complete optimizer-state composition, rollback procedure, and
Algorithm~\ref{alg:scs_opd} are provided in
Appendix~\ref{app:full_training_procedure}.

\section{Experiments}
\label{sec:experiments}

\subsection{Experimental Setup}
\label{sec:experimental_setup}

\paragraph{Models and baselines.}
Our primary configuration uses Qwen3-1.7B as the student and Qwen3-4B-Non-Thinking-RL-Math as the teacher. We compare SCS-OPD with Reverse-KL, Forward-KL, Entropy-aware On-Policy Distillation (EOPD), TSD, and GRPO. SCS-OPD, EOPD, Reverse-KL, Forward-KL, and GRPO are evaluated with seeds 17, 21, and 42; TSD has results for seeds 21 and 42. The main table uses seed 21, where all six main methods are available, and the appendix retains every reported seed. A second configuration uses DeepSeek-R1-Distill-Qwen-1.5B with a 7B teacher and compares SCS-OPD, EOPD, TSD, and Reverse-KL at seed 17.

\paragraph{Benchmarks and evaluation.}
We evaluate mathematical reasoning on AIME24, AIME25, AMC23, and MATH500. AIME24/25 use Avg@8, while AMC23/MATH500 use Avg@5. Mathematical generation uses temperature $T=1.0$, top-$p=0.95$, top-$k=-1$, and MathVerify regrading without regeneration. MMLU 5-shot and HumanEval pass@1 provide additional capability diagnostics. Scores are percentages, and reported gains are percentage-point differences. Full settings and per-run results appear in Appendices~\ref{app:implementation_details} and~\ref{app:full_results}.

\subsection{Main Results}
\label{sec:main_results}

\paragraph{Primary comparison.}
Table~\ref{tab:baseline_comparison} compares all six main methods at seed 21. SCS-OPD leads AIME24, AIME25, and MATH500, demonstrating gains across both AIME evaluations and the broader MATH500 benchmark. 

\begin{table}[!htbp]
\centering
\small
\setlength{\tabcolsep}{4.2pt}
\caption{
Mathematical reasoning results in the Qwen3-4B $\rightarrow$ Qwen3-1.7B configuration using common seed 21.
Scores are percentages. AIME24/25 use Avg@8 and AMC23/MATH500 use Avg@5.
}
\label{tab:baseline_comparison}
\begin{tabular}{lcccc}
\toprule
Method & AIME24 & AIME25 & AMC23 & MATH500 \\
\midrule
GRPO & 15.8 & 10.0 & 46.5 & 71.8 \\
TSD & 19.6 & 16.7 & 51.5 & 77.1 \\
Reverse-KL & 54.2 & 40.0 & 86.5 & 90.8 \\
Forward-KL & 52.2 & 40.0 & \textbf{91.0} & 91.3 \\
EOPD & 54.3 & 39.6 & 89.0 & 91.0 \\
SCS-OPD & \textbf{54.6} & \textbf{41.7} & 88.5 & \textbf{92.4} \\
\bottomrule
\end{tabular}
\end{table}

SCS-OPD outperforms Reverse-KL on all four benchmarks and EOPD on three.

\paragraph{Consistency across random seeds.}
Across seeds 17, 21, and 42, SCS-OPD has the highest reported AIME24 and MATH500 score at each seed; complete per-seed comparisons are in Appendix~\ref{app:full_math_results}. {We report three-seed means and 95\% confidence intervals in Table~\ref{tab:scs_seed_means}. SCS-OPD has higher mean accuracy than both Reverse-KL and EOPD on all four benchmarks. Individual runs vary. On AIME25 at seed 42, SCS-OPD scores 39.2\%, compared with 42.9\% for Reverse-KL and 45.0\% for EOPD.}

\paragraph{Residual strength and selective gating.}
{With the same auxiliary packs and one committed auxiliary update per step, we omit the residual ($F$-only), include it for every pack (All-$R$), or select it by trial gain (SCS-OPD). Table~\ref{tab:fr_ablation_main} shows the seed-17 comparison at the default weight.}

\begin{table}[!htbp]
\centering
\small
\setlength{\tabcolsep}{4.4pt}
\caption{
Controlled Qwen3 seed-17 ablation of intra-category supervision.
Scores are percentages. AIME24/25 use Avg@8 and AMC23/MATH500 use Avg@5; bold indicates the best value, including ties.
}
\label{tab:fr_ablation_main}
\begin{tabular}{lcccc}
\toprule
Variant & AIME24 & AIME25 & AMC23 & MATH500 \\
\midrule
$F$-only & 54.6 & 42.1 & 87.5 & 91.2 \\
$F+\mathrm{All}\text{-}R$ & \textbf{56.7} & 42.1 & 90.5 & 91.6 \\
SCS-OPD & \textbf{56.7} & \textbf{44.2} & \textbf{91.0} & \textbf{92.7} \\
\bottomrule
\end{tabular}
\end{table}

We fix $\beta=1.0$ for the main experiments. In a separate sensitivity analysis, we compare $\beta\in\{0.1,0.5,0.8,1.0,1.2\}$ across seeds 17, 21, and 42 (Table~\ref{tab:appendix_beta}). SCS-OPD exceeds All-$R$ in all 20 benchmark--weight comparisons by 0.23--2.00 percentage points in three-seed mean accuracy. It exceeds $F$-only in 18 of 20 comparisons. Its four-benchmark average is higher than both controls at every tested weight.

\paragraph{Transfer to a second teacher--student configuration.}
{In the second teacher--student configuration, SCS-OPD leads on three of four mathematics benchmarks, providing an additional test of transfer beyond the primary Qwen3 pairing; full mathematical and capability results are reported in Appendix~\ref{app:second_pair}.}

\paragraph{Out-of-domain capabilities.}
{On Qwen3, SCS-OPD, Reverse-KL, and EOPD all average 60.2 on MMLU to one decimal place. Their HumanEval means are 35.5, 33.1, and 33.9, respectively (Table~\ref{tab:appendix_qwen_ood}). Across the five SCS weights at seed 17, MMLU ranges from 60.2 to 60.3 and HumanEval from 32.3 to 36.0 (Table~\ref{tab:appendix_beta_cap}). These results show no consistent decline on either diagnostic.}

\subsection{Mechanistic Analysis}
\label{sec:mechanism}

We ask whether within-category supervision is uniformly compatible with category-level alignment. Candidate-level reverse KL decomposes into category alignment $F$ and a conditional term, while the implemented residual $R$ uses detached category weights. We examine four related aspects: the distribution of intra-category supervision, the effects of category-preserving reallocations on token-level objectives and gradients, the compatibility of residual-reducing updates with $F$, and the effectiveness of selective gating across different grouping rules.

\begin{figure}[!htb]
\centering
\includegraphics[draft=false,width=\linewidth]{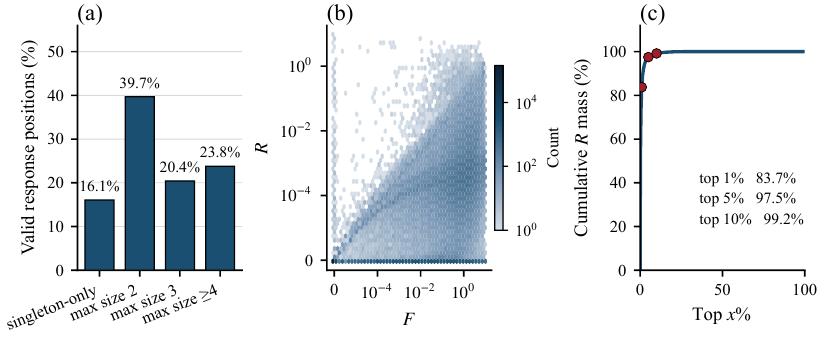}
\caption{Characterizing intra-category supervision in token-level OPD. (a) Category-size coverage. (b) Distribution of inter-category and intra-category objectives. (c) Cumulative intra-category mass ranked by $R$.}
\label{fig:fr_structure}
\end{figure}

\subsubsection{Intra-category supervision is sparse but highly concentrated}

Figure~\ref{fig:fr_structure}(a) shows that 16.1\% of valid response positions contain only singleton categories, while 39.7\% have a maximum category size of two. However, only 34.1\% of eligible positions have non-zero $R$ (Figure~\ref{fig:fr_structure}(b)). The signal is highly concentrated: the top 1\%, 5\%, and 10\% of eligible positions ranked by $R$ account for 83.7\%, 97.5\%, and 99.2\% of the total residual contribution, respectively (Figure~\ref{fig:fr_structure}(c)). Thus, residual supervision is sparse and concentrated, and its magnitude alone does not establish whether it benefits category-level alignment.

\subsubsection{Within-category allocation changes token-level objectives and gradients}

\begin{figure}[!htb]
\centering
\includegraphics[draft=false,width=\linewidth]{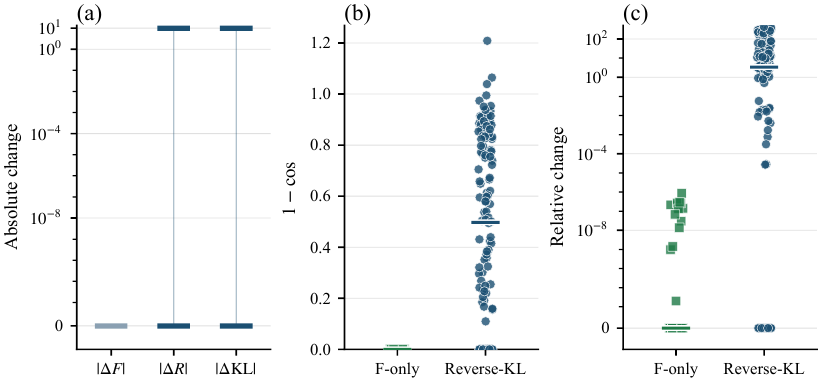}
\caption{Semantic-preserving perturbations reveal the sensitivity of token-level OPD under fixed category-level distributions. (a) Objective changes under fixed category distribution. (b) Gradient direction changes. (c) Relative gradient variation.}
\label{fig:token_sensitivity}
\end{figure}

To isolate within-category effects, we perturb token probabilities while preserving each category mass $Q_c$. The maximum absolute mass deviation is $2.331\times10^{-15}$. Figure~\ref{fig:token_sensitivity}(a) shows that the mean absolute change in $F$ is only $4.968\times10^{-19}$, whereas those in $R$ and token-level reverse KL on the normalized teacher top-$64$ support are both 2.833.

For the final attention output projection, the mean gradient-direction change $1-\cos(g,g')$ is $3.306\times10^{-8}$ for $F$ and 0.4581 for reverse KL (Figure~\ref{fig:token_sensitivity}(b)); the median relative change in the reverse-KL gradient is 3.40 (Figure~\ref{fig:token_sensitivity}(c)). Thus, within-category reallocations can substantially change token-level objectives and gradients while leaving category-level alignment nearly unchanged.

\subsubsection{Residual-reducing updates are not always compatible with category alignment}

\begin{figure}[!htb]
\centering
\includegraphics[draft=false,width=\linewidth]{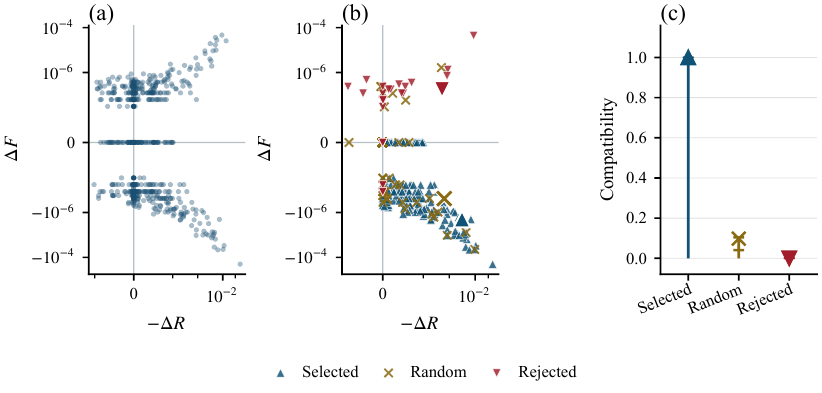}
\caption{Selective gating preferentially selects compatible intra-category updates. (a) Update landscape. (b) Selected/Random/Rejected updates. (c) Compatibility rate with 95\% confidence interval.}
\label{fig:gating}
\end{figure}

We evaluate local candidate updates in terms of $-\Delta R$ and $\Delta F$ (Figure~\ref{fig:gating}(a)). Among updates that reduce $R$, 44.4\% also reduce $F$, 17.1\% leave $F$ effectively unchanged ($|\Delta F|\leq10^{-12}$), and 38.4\% increase $F$. Hence, reducing within-category discrepancy can either help or hinder category-level alignment: removing all residuals may discard useful information, while retaining them indiscriminately may introduce conflicting updates.

\subsubsection{Selective gating preferentially retains compatible updates}

SCS-OPD compares one-step AdamW trials using $F+\beta R$ and $F$, starting from the same parameters and persistent optimizer state, and accepts a residual only if its trial yields a lower post-update category loss (Equation~\eqref{eq:scs_gate}). We define compatibility as $C=\mathbb{1}[\Delta R<0\land\Delta F\leq0]$. Figures~\ref{fig:gating}(b) and (c) show compatibility rates of 100\%, 9.7\%, and 0\% for Selected, Random, and Rejected updates, respectively. Selected candidates also differ in initial $R$ and update magnitude; thus, this local diagnostic is not magnitude-matched. The downstream effect of selection is evaluated by the controlled training results in Table~\ref{tab:fr_ablation_main}.

\begin{figure}[!htbp]
\centering
\includegraphics[draft=false,width=\linewidth]{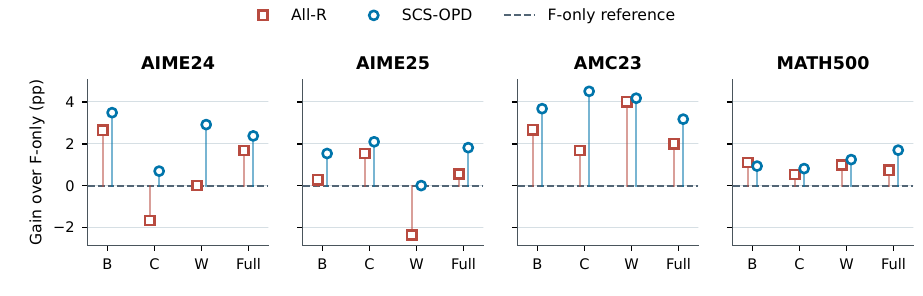}
\caption{{For each benchmark and partition, we plot three-seed mean accuracy relative to $F$-only (dashed zero line). The vertical gap between the SCS circle and the All-$R$ square gives the gain from selection in percentage points. B groups exact forms and equal numerals. C and W add casefold and WordNet to B, respectively. Full adds both.}}
\label{fig:grouping_controls}
\end{figure}

\paragraph{{Residual selection across grouping rules.}}
{Figure~\ref{fig:grouping_controls} compares All-$R$ and SCS-OPD under four grouping rules, using the same auxiliary packs and one formal auxiliary update per step. SCS-OPD outperforms All-$R$ in 15 of 16 benchmark--grouping comparisons. Under Base grouping (exact forms and complete numerals), it leads on three of four benchmarks, with MATH500 as the exception. Under Full grouping, SCS-OPD also has higher three-seed mean accuracy than Top-1 and Top-2 on all four benchmarks (Table~\ref{tab:scs_seed_means}), which retain only the one or two highest-gain residuals. These results suggest that the benefit of SCS-OPD comes from selective residual retention rather than a particular grouping rule or indiscriminate residual injection.}

\subsection{Training Cost and Matched-Time Comparison}
\label{sec:training_cost}

\begin{figure}[!htbp]
\centering
\includegraphics[draft=false,width=0.90\linewidth]{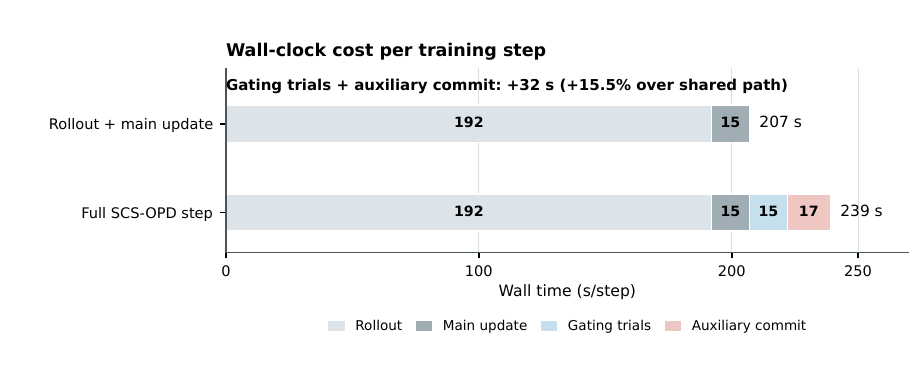}
\caption{Wall-clock time per SCS-OPD step. Rollout and the main update take 207 seconds; parallel gating trials and the auxiliary commit add 32 seconds, yielding 239 seconds per step (15.5\% over the rollout-plus-main-update path).}
\label{fig:training_cost}
\end{figure}

{Rollout and the main update take 207 seconds per step. Parallel gating trials add 15 seconds and the auxiliary commit adds 17, bringing the total to 239 seconds (+15.5\%, Figure~\ref{fig:training_cost}). The three controlled policies share the commit, so only the trials are specific to selection (Table~\ref{tab:scs_timing}). In a separate comparison, we extended Reverse-KL training to match the total SCS-OPD training time. Its best observed benchmark performance did not improve with the extra time, remaining approximately 2 percentage points below SCS-OPD on average across the four benchmarks.}

\section{Conclusion}
\label{sec:conclusion}

We presented Structured Category-wise Selective On-Policy Distillation, which separates semantic-category alignment from fine-grained intra-category supervision and selects residuals through matched finite-step optimizer trials. The method addresses an optimization interaction: category alignment should not require uniform imitation of every within-category preference, but removing all such preferences also discards useful teacher information.

The experiments support this distinction at both training and local-update levels. SCS-OPD leads AIME24 and MATH500 at each of three Qwen3 seeds, exceeds Reverse-KL in 10 of 12 matched mathematical comparisons, and leads three of four benchmarks in a second teacher--student configuration. At seed 17 and the default weight, SCS-OPD improves on $F$-only across all four mathematical tasks and on uniform residual supervision on three while tying the fourth. Mechanistic probes explain why selection is relevant: residual supervision is sparse and concentrated, within-category allocation can redirect token-level gradients without changing category masses, and residual-reducing updates can either help or hinder category alignment. Together, these findings support \emph{selective fine-grained transfer} as an effective complement to semantic-category supervision.

The scope remains mathematical reasoning with the reported model configurations. Grouping is a lexical approximation, trial updates add training cost, and packwise acceptance does not guarantee aggregate-update or held-out improvement. {The residual-weight sweep covers three training seeds for mathematics, but only seed 17 for MMLU and HumanEval.} The local Selected/Random/Rejected groups are not magnitude-matched. Improving contextual grouping and reducing selector cost are natural next steps.

\subsection*{AI Use Statement}

\textbf{Writing and Editing.} AI tools assisted in drafting, revising, and polishing the manuscript, including improving clarity and formatting LaTeX content.

\textbf{Code Development and Data Visualization.} AI tools assisted in writing and debugging code, constructing and organizing the trial data packs used in the selective gating procedure, processing and analyzing experimental data, and performing numerical calculations.

\textbf{Literature and References.} AI tools assisted in retrieving and summarizing related literature and preparing references. All citations were verified by the authors.

The authors reviewed all AI-assisted outputs and take full responsibility for the final manuscript.

\subsection*{Ethics statement}
This work studies on-policy distillation for mathematical reasoning using public model weights and mathematical prompt corpora. It does not involve human subjects or sensitive personal data. We do not claim deployment readiness beyond the reported academic setting.

\subsection*{Reproducibility statement}
The optimization, semantic-grouping, and evaluation settings are provided in Appendix~\ref{app:implementation_details}. Method details and the finite-step selector appear in Section~\ref{sec:method} and Appendix~\ref{app:scs_details}. Appendix~\ref{app:full_results} reports individual-seed benchmarks, both residual ablations, the complete five-value residual-weight sweep, and second-configuration results. 

\bibliography{allinone_iclr}
\bibliographystyle{iclr2027_conference}


\appendix
\setlength{\textfloatsep}{8pt plus 1pt minus 2pt}
\setlength{\floatsep}{6pt plus 1pt minus 1pt}
\setlength{\intextsep}{6pt plus 1pt minus 1pt}

\section{Additional Method Details}
\label{app:scs_details}

\subsection{WordNet-Based Category Construction}
\label{app:scs_grouping}

Categories are local to the candidate support at a prefix. We decode
candidate token IDs and use rule-based edges to construct an
undirected graph. The constrained connected components are remapped
to contiguous category IDs. Table~\ref{tab:scs_merge_rules} summarizes
the admissible merges. Lexical component construction is independent
of candidate ordering; prohibited or oversized lexical merges do not
delete candidates or their probability mass.

\begin{table}[!htbp]
\centering
\small
\caption{Grouping rules used by the reference implementation.
Exact-form and numeric equivalence are exempt from the lexical size caps.}
\label{tab:scs_merge_rules}
\begin{tabular}{
    p{0.19\linewidth}
    p{0.49\linewidth}
    p{0.22\linewidth}
}
\toprule
Edge type & Eligibility & Size constraint \\
\midrule
Exact form
& Identical decoded surface strings
& Uncapped \\

Complete numeral
& Matching confirmed complete-number value keys
& Uncapped \\

Language casefold
& Nonmathematical, nonnumeric forms with the same casefolded form
& At most 4 tokens and 1 canonical form \\

WordNet synset
& Eligible natural-language forms sharing a synset;
  compatible POS/morphology; not linked solely by a common
  morphological root
& At most 2 tokens and 2 forms \\
\bottomrule
\end{tabular}
\end{table}

The lexical minimum alphanumeric length is three. Mathematical
variables, operators, and expression fragments are excluded from
WordNet edges. Case normalization is a separate language rule, not
an exact string match, and does not identify case-sensitive variables.
Numeric normalization is restricted to complete numeric forms; it
must not reinterpret a token fragment as a full mathematical value.

The implementation calls this backend \texttt{lexsubcon}. The method
uses lexical-resource-based candidate relations associated with
lexical substitution research, including
LexSubCon~\citep{michalopoulos-etal-2022-lexsubcon}, but does not execute
LexSubCon's contextual substitution and ranking pipeline. We therefore
describe it as WordNet-based grouping. WordNet membership and component
size restrictions provide a reproducible lexical approximation, not a
proof of contextual semantic equivalence.

\paragraph{Additional grouping details moved from the main text.}
Identical decoded forms and complete numerals with the same verified numeric
value may be grouped. For eligible natural-language tokens, we additionally
allow case variants and shared-synset pairs with compatible lexical
part-of-speech and morphological information; inflection alone is
insufficient. Mathematical variables, operators, and expression fragments are
excluded from lexical synonym matching. In particular, distinct numeric
values and case-sensitive mathematical variables remain separate. Size
constraints on lexical components limit transitive over-grouping without
removing candidates from the support. The partition is fixed during
differentiation and is not assumed to be error-free.

\subsection{Normalization, Coupling, and Detached Gradients}
\label{app:scs_analysis}

\paragraph{The support normalizer matters.}
At a fixed support and partition,
$\bar p_i=\widetilde P_c u_{i\mid c}$ and
$\bar q_i=\widetilde Q_c t_{i\mid c}$ for $i\in C_c$.
Substituting into candidate-level reverse KL gives
\begin{equation}
\begin{aligned}
D_{\mathrm{KL}}(\bar p\|\bar q)
&=\sum_c\sum_{i\in C_c}\widetilde P_c u_{i\mid c}
  \left[
      \log\frac{\widetilde P_c}{\widetilde Q_c}
      +\log\frac{u_{i\mid c}}{t_{i\mid c}}
  \right]\\
&=F+\sum_c\widetilde P_c d_c
=F+W.
\end{aligned}
\end{equation}
This identity refers to normalized candidate distributions and does
not equal full-vocabulary KL unless the support covers the vocabulary.
The forward value of the implemented residual is
$\sum_cP_cd_c=Z_pW$. Consequently, reporting $F+R$ as normalized
candidate KL would require $Z_p=1$, even before considering gradients.
Within normalized control packs this value condition holds, while
stop-gradient still changes the backward computation.

\paragraph{A conditional mass-allocation calculation.}
Assume $\widetilde Q_c>0$, hold the finite discrepancies $d_c$ fixed,
and allow $\widetilde P$ to vary over the probability simplex.
The objective is
\begin{equation}
J(\widetilde P)
=\sum_c\widetilde P_c\log\frac{\widetilde P_c}{\widetilde Q_c}
 +\sum_c\widetilde P_c d_c.
\end{equation}
For a Lagrange multiplier $\xi$, stationarity gives
\begin{equation}
\log\frac{\widetilde P_c}{\widetilde Q_c}+1+d_c+\xi=0.
\end{equation}
Normalization yields
\begin{equation}
\widetilde P_c^\star
=
\frac{\widetilde Q_c\exp(-d_c)}
     {\sum_j\widetilde Q_j\exp(-d_j)},
\label{eq:scs_mass_coupling}
\end{equation}
and strict convexity on the simplex interior establishes uniqueness.
For two categories $c,j$,
\begin{equation}
\frac{\widetilde P_c^\star}{\widetilde P_j^\star}
=
\frac{\widetilde Q_c}{\widetilde Q_j}
\exp[-(d_c-d_j)].
\end{equation}
Thus a larger fixed conditional discrepancy lowers a category's
mass relative to categories with smaller discrepancies. The
assumption is deliberately local: in a neural student, both
conditional distributions and masses normally change during training.

\paragraph{What stop-gradient does and does not remove.}
Let $R_{\mathrm{raw}}=\sum_cP_cd_c$ without detachment. Then
\begin{equation}
\nabla_\theta R_{\mathrm{raw}}
=\sum_c d_c\nabla_\theta P_c
 +\sum_cP_c\nabla_\theta d_c,
\qquad
\nabla_\theta R=\sum_cP_c\nabla_\theta d_c.
\end{equation}
Removing the first term does not constrain the actual update to
preserve category probabilities. Setting $\beta=1$ therefore does not
recover the ordinary candidate-KL gradient, even on a normalized support.

\subsection{Interpreting the Finite-Step Selector}
\label{app:scs_gate_analysis}

Let $\delta_F=\theta_b^F-\theta_0$ and
$\delta_{FR}=\theta_b^{FR}-\theta_0$ be the actual AdamW trial updates.
If $F_b$ has a locally Lipschitz Hessian, Taylor expansion gives
\begin{equation}
\begin{aligned}
\Gamma_b={}&
-\nabla F_b(\theta_0)^{\top}(\delta_{FR}-\delta_F)\\
&-\frac12\left[
\delta_{FR}^{\top}H_b\delta_{FR}
-\delta_F^{\top}H_b\delta_F
\right]\\
&+O\!\left(
\|\delta_{FR}\|^3+\|\delta_F\|^3
\right),
\end{aligned}
\end{equation}
where $H_b=\nabla^2F_b(\theta_0)$. The implemented selector measures
$\Gamma_b$ directly; it neither evaluates this expansion nor isolates
its second-order term. For AdamW, the difference
$\delta_{FR}-\delta_F$ depends on the existing first and second moments
and need not be proportional to $-\beta\nabla R_b$.

The strict gate has zero comparison margin. A positive $\Gamma_b$
is not a noise-floor certificate; numerical stability and transfer
beyond the probed pack require empirical evaluation.

\subsection{Complete Sequential Training Procedure}
\label{app:full_training_procedure}

Section~\ref{sec:scs_training} gives the two committed training objectives.
Here we provide the complete optimizer-state composition and pseudocode.

Let $\nu_n$ and $\omega_n$ denote the independent actor and auxiliary
optimizer states. The complete iteration is
\begin{equation}
\begin{aligned}
(\theta_n^+,\nu_{n+1})
&=\mathsf{U}_{\mathrm{actor}}
   (\theta_n,\nu_n;\mathcal{L}_{\mathrm{main}}),\\
A_n&=\mathsf{Select}(\theta_n^+,\omega_n;\mathcal{B}),\\
(\theta_{n+1},\omega_{n+1})
&=\mathsf{U}_{\alpha}
   (\theta_n^+,\omega_n;\mathcal{L}_{\mathrm{aux}}(\,\cdot\,;A_n)).
\end{aligned}
\label{eq:scs_composition}
\end{equation}
Here $\mathsf{U}_{\mathrm{actor}}$ includes the configured mini-batch
optimization schedule. Both committed stages update all trainable
student parameters. Auxiliary moments and step counters persist
across iterations and checkpoints, including iterations in which
all residuals are rejected. The two stages form a sequential
optimization procedure, rather than one backward pass on a combined
rollout--control loss.

The trials and commit share the auxiliary update rule. Grouping details and the reference configuration
are provided in Appendix~\ref{app:scs_details}.

\begin{algorithm}[!htb]
\caption{SCS-OPD with packwise residual selection}
\label{alg:scs_opd}
\begin{algorithmic}[1]
\REQUIRE Student $\theta$, frozen teacher $\pi_T$,
control packs $\mathcal{B}$, residual weight $\beta$,
actor and auxiliary optimizer states $\nu,\omega$
\FOR{each training iteration}
    \STATE Sample student rollouts and collect prefixes $\mathcal{D}$
    \STATE Gather teacher top-$K$ support and both models' probabilities
    \STATE Build local categories; form $\mathcal{L}_{\mathrm{main}}$
    by Equation~\eqref{eq:scs_main_loss}
    \STATE $(\theta,\nu)\leftarrow
    \mathsf{U}_{\mathrm{actor}}
    (\theta,\nu;\mathcal{L}_{\mathrm{main}})$
    \STATE Snapshot $(\theta_0,\omega_0)\leftarrow(\theta,\omega)$
    \FOR{each usable pack $b\in\mathcal{B}$}
        \STATE $(\theta,\omega)\leftarrow
        \mathsf{U}_{\alpha}
        (\theta_0,\omega_0;F_b+\beta R_b)$
        \STATE $f_b^{FR}\leftarrow F_b(\theta)$;
        restore $(\theta,\omega)\leftarrow(\theta_0,\omega_0)$
        \STATE $(\theta,\omega)\leftarrow
        \mathsf{U}_{\alpha}(\theta_0,\omega_0;F_b)$
        \STATE $f_b^{F}\leftarrow F_b(\theta)$;
        restore $(\theta,\omega)\leftarrow(\theta_0,\omega_0)$
        \STATE $A_b\leftarrow\mathbf{1}[f_b^{FR}<f_b^{F}]$
    \ENDFOR
    \STATE Recompute $\mathcal{L}_{\mathrm{aux}}$
    using the fixed gates $A$
    (Equation~\eqref{eq:scs_aux_loss})
    \STATE $(\theta,\omega)\leftarrow
    \mathsf{U}_{\alpha}
    (\theta_0,\omega_0;\mathcal{L}_{\mathrm{aux}})$
    \STATE Retain committed parameters and both optimizer states
\ENDFOR
\end{algorithmic}
\end{algorithm}

\subsection{Reference Training Configuration}
\label{app:scs_config}

Table~\ref{tab:scs_config} records the reference configuration.
The main and auxiliary optimizers have separate persistent states;
only the committed auxiliary step advances the stored auxiliary
moments and step counters. Each trial starts from the same saved
state and is fully rolled back. Auxiliary state must also be restored
when training resumes from a checkpoint.

\begin{table}[!htb]
\centering
\small
\caption{Reference SCS-OPD configuration.}
\label{tab:scs_config}
\begin{tabular}{ll}
\toprule
Setting & Value \\
\midrule
Rollout main objective & $0.5F$ \\
Residual coefficient $\beta$ & $1.0$ \\
Teacher candidate support & Top-$64$ \\
Auxiliary optimizer / learning rate
& AdamW / $10^{-6}$ (persistent state) \\
Auxiliary update frequency & Every training iteration \\
Residual gate & $\Gamma_b>0$; ties reject \\
Class-loss / entropy prefilters & Disabled / disabled \\
Policy-gradient / reference-KL loss & Disabled / disabled \\
Lexical backend / minimum alphanumeric length
& WordNet-based / $3$ \\
Casefold / synonym component cap & $4$ / $2$ tokens \\
Training batch / mini-batch / rollouts per prompt
& $24$ / $12$ / $2$ \\
\bottomrule
\end{tabular}
\end{table}

If $B$ packs are probed, an auxiliary call performs two temporary
forward/backward/optimizer steps and two post-update evaluations per
pack, followed by one backward/optimizer step on the aggregate gated
objective. Trial parameter and optimizer snapshots can be reused
sequentially across packs. No additional network is introduced, and
the grouping and selection procedure is used during training only.

\section{Full Experimental Results}
\label{app:full_results}

\subsection{Complete Qwen3 Mathematical Reasoning Results}
\label{app:full_math_results}

\begin{table}[!htbp]
\centering
\scriptsize
\setlength{\tabcolsep}{4.2pt}
\caption{
Complete mathematical reasoning results for the primary Qwen3 configuration.
Scores are percentages. AIME24/25 use Avg@8; AMC23/MATH500 use Avg@5.
Bold indicates the best result within each training seed.
}
\label{tab:appendix_qwen_math}
\begin{tabular}{llcccc}
\toprule
Method & Seed & AIME24 & AIME25 & AMC23 & MATH500 \\
\midrule
GRPO & 17 & 14.6 & 10.0 & 41.5 & 71.7 \\
Reverse-KL & 17 & 54.2 & 40.8 & \textbf{91.5} & 91.5 \\
Forward-KL & 17 & 55.8 & 40.0& 88.5& 91.0 \\
EOPD & 17 & 50.8 & 38.3 & 85.0 & 90.0 \\
SCS-OPD & 17 & \textbf{56.7} & \textbf{44.2} & 91.0 & \textbf{92.7} \\
\midrule
GRPO & 21 & 15.8 & 10.0 & 46.5 & 71.8 \\
TSD & 21 & 19.6 & 16.7 & 51.5 & 77.1 \\
Reverse-KL & 21 & 54.2 & 40.0 & 86.5 & 90.8 \\
Forward-KL & 21 & 52.2 & 40.0 & \textbf{91.0} & 91.3 \\
EOPD & 21 & 54.3 & 39.6 & 89.0 & 91.0 \\
SCS-OPD & 21 & \textbf{54.6} & \textbf{41.7} & 88.5 & \textbf{92.4} \\
\midrule
GRPO & 42 & 15.0 & 6.7 & 46.5 & 72.2 \\
TSD & 42 & 22.5 & 18.8 & 56.0 & 76.8 \\
Reverse-KL & 42 & 50.0 & 42.9 & 88.0 & 91.1 \\
Forward-KL & 42 & 54.3 & 41.0 & 86.0 & 91.4 \\
EOPD & 42 & 52.1 & \textbf{45.0} & 89.5 & 91.7 \\
SCS-OPD & 42 & \textbf{55.4} & 39.2 & \textbf{90.5} & \textbf{93.0} \\
\bottomrule
\end{tabular}
\end{table}

SCS-OPD is highest on AIME24 and MATH500 within each reported seed. Against Reverse-KL, its AIME24 gains are 2.5, 0.4, and 5.4 points for seeds 17, 21, and 42, and its MATH500 gains are 1.2, 1.6, and 1.9 points. Against EOPD, the corresponding gains are 5.9/0.3/3.3 on AIME24 and 2.7/1.4/1.3 on MATH500. The pattern supports repeatability of these two benchmark advantages across the three reported training seeds.

The exceptions also matter. At seed 42, EOPD, Reverse-KL, and Forward-KL exceed SCS-OPD on AIME25; at seed 17, Reverse-KL is 0.5 points higher on AMC23; at seed 21, Forward-KL and EOPD are higher on AMC23. SCS-OPD wins 10 of 12 matched benchmark--seed comparisons against each of Reverse-KL and EOPD. {We quantify uncertainty across training seeds in Table~\ref{tab:scs_seed_means}.}

\subsection{\texorpdfstring{Controlled $F/R$ Ablation}{Controlled F/R Ablation}}
\label{app:fr_ablation}

Table~\ref{tab:appendix_fr_ablation} reports the full seed-17 comparison used in Table~\ref{tab:fr_ablation_main}, including capability-retention diagnostics where available.

\begin{table}[!htbp]
\centering
\scriptsize
\caption{
Controlled Qwen3 seed-17 ablation of intra-category supervision.
Scores are percentages; MMLU uses 5-shot evaluation and HE denotes HumanEval pass@1.
}
\label{tab:appendix_fr_ablation}
\resizebox{\linewidth}{!}{
\begin{tabular}{lcccccc}
\toprule
Variant & AIME24 & AIME25 & AMC23 & MATH500 & MMLU & HE \\
\midrule
$F$-only & 54.6 & 42.1 & 87.5 & 91.2 & \textbf{60.2} & \textbf{35.4} \\
$F+\mathrm{All}\text{-}R$ & \textbf{56.7} & 42.1 & 90.5 & 91.6 & 60.1 & 32.3 \\
SCS-OPD & \textbf{56.7} & \textbf{44.2} & \textbf{91.0} & \textbf{92.7} & \textbf{60.2} & \textbf{35.4} \\
\bottomrule
\end{tabular}
}

\end{table}

The controlled variants retain the category-level objective and differ in residual use: $F$-only removes intra-category supervision, $F+\mathrm{All}\text{-}R$ retains it unconditionally, and SCS-OPD selects it. Uniform residual supervision already improves three mathematical benchmarks over $F$-only, demonstrating that the fine-grained signal is useful. Selection further improves AIME25, AMC23, and MATH500 while preserving AIME24. In benchmark order, SCS-OPD gains 2.1/2.1/3.5/1.5 points over $F$-only and 0.0/2.1/0.5/1.1 points over All-$R$.

On additional capabilities, SCS-OPD matches $F$-only at 60.2 MMLU and 35.4 HumanEval, while the all-residual variant records 60.1 and 32.3. Thus, the measured mathematical gain from selection is not accompanied by a lower score on either of these two diagnostics relative to $F$-only. Appendix~\ref{app:beta_ablation} extends the comparison to five weights and three training seeds.

\subsection{\texorpdfstring{Sensitivity to the Residual Weight $\beta$}{Sensitivity to the Residual Weight beta}}
\label{app:beta_ablation}

Table~\ref{tab:appendix_beta} compares $F$-only, All-$R$, and SCS-OPD across five residual weights using the same three training seeds (17, 21, and 42). The same $F$-only reference applies to every weight because its update contains no residual. AIME24 and AIME25 use Avg@8. AMC23 and MATH500 use Avg@5.

\begin{table}[!htbp]
\centering
\scriptsize
\setlength{\tabcolsep}{2.5pt}
\caption{Three-seed residual-weight ablation on Qwen3. Entries are mean accuracy [95\% CI] across seeds 17, 21, and 42 (\%). The shared $F$-only row applies at every $\beta$. Avg. is the unweighted mean of the four reported benchmark means.}
\label{tab:appendix_beta}
\resizebox{\linewidth}{!}{
\begin{tabular}{@{}llccccc@{}}
\toprule
$\beta$ & Method & AIME24 & AIME25 & AMC23 & MATH500 & Avg. \\
\midrule
--- & $F$-only & 53.19 [50.03, 56.36] & 39.86 [34.97, 44.75] & 86.83 [84.94, 88.73] & 91.00 [90.50, 91.50] & 67.72 \\
\midrule
0.1 & All-$R$ & 53.06 [50.45, 55.66] & 37.08 [36.05, 38.12] & 85.00 [83.76, 86.24] & 92.40 [91.90, 92.90] & 66.89 \\
 & SCS-OPD & 53.75 [52.71, 54.79] & 38.33 [37.30, 39.37] & 87.00 [85.76, 88.24] & 93.13 [92.78, 93.48] & 68.05 \\
\addlinespace[2pt]
0.5 & All-$R$ & 55.56 [52.23, 58.88] & 40.42 [39.38, 41.45] & 89.33 [84.63, 94.04] & 92.40 [91.90, 92.90] & 69.43 \\
 & SCS-OPD & 55.97 [54.39, 57.55] & 41.39 [39.81, 42.97] & 90.17 [88.27, 92.06] & 92.80 [92.30, 93.30] & 70.08 \\
\addlinespace[2pt]
0.8 & All-$R$ & 50.56 [48.97, 52.14] & 42.64 [40.03, 45.24] & 87.17 [85.27, 89.06] & 92.40 [91.90, 92.90] & 68.19 \\
 & SCS-OPD & 51.81 [50.22, 53.39] & 43.33 [42.30, 44.37] & 89.00 [87.76, 90.24] & 92.84 [92.48, 93.20] & 69.25 \\
\addlinespace[2pt]
1.0 & All-$R$ & 54.86 [50.94, 58.78] & 40.42 [36.28, 44.56] & 88.83 [85.04, 92.63] & 91.73 [91.16, 92.31] & 68.96 \\
 & SCS-OPD & 55.56 [52.95, 58.16] & 41.67 [35.46, 47.88] & 90.00 [86.71, 93.29] & 92.69 [91.95, 93.44] & 69.98 \\
\addlinespace[2pt]
1.2 & All-$R$ & 54.03 [50.11, 57.95] & 40.00 [38.96, 41.04] & 90.33 [85.63, 95.04] & 92.48 [91.52, 93.44] & 69.21 \\
 & SCS-OPD & 54.31 [52.72, 55.89] & 40.97 [39.39, 42.55] & 91.17 [89.27, 93.06] & 92.71 [92.46, 92.96] & 69.79 \\
\bottomrule
\end{tabular}
}

\end{table}

The largest four-benchmark average for SCS-OPD is 70.08\% at $\beta=0.5$, compared with 69.98\% at the main setting of $\beta=1.0$. The best weight varies by benchmark. SCS-OPD trails $F$-only on AIME25 at $\beta=0.1$ and on AIME24 at $\beta=0.8$. These comparisons describe sensitivity to a common coefficient. We use the same default of $\beta=1.0$ for all main results.

\begin{table}[!htbp]
\centering
\footnotesize

\caption{Seed-17 capability diagnostics for SCS-OPD across residual weights.}
\label{tab:appendix_beta_cap}
\begin{tabular}{lcc}
\toprule
$\beta$ & MMLU (5-shot) & HumanEval (pass@1) \\
\midrule
0.1 & 60.2 & 35.0 \\
0.5 & 60.3 & 35.4 \\
0.8 & 60.3 & 32.3 \\
1.0 & 60.2 & 35.4 \\
1.2 & 60.2 & 36.0 \\
\bottomrule
\end{tabular}
\end{table}

These single-seed capability diagnostics are secondary to the three-seed mathematical comparison. MMLU varies only from 60.2 to 60.3, while HumanEval ranges from 32.3 to 36.0; we do not use either diagnostic to select $\beta$.

\subsection{Additional Capability Evaluation}
\label{app:ood_results}

\begin{table}[!htbp]
\centering
\scriptsize
\setlength{\tabcolsep}{4.6pt}
\caption{
Additional capability evaluations for the primary Qwen3 configuration.
Scores are percentages. HumanEval uses pass@1.
}
\label{tab:appendix_qwen_ood}
\begin{tabular}{llcc}
\toprule
Method & Seed & MMLU 5-shot & HumanEval \\
\midrule
GRPO & 17 & 60.3 & 36.1 \\
Reverse-KL & 17 & 60.2 & 32.3 \\
EOPD & 17 & 60.2 & 33.5 \\
SCS-OPD & 17 & 60.2 & 35.4 \\
\midrule
GRPO & 21 & 60.2 & 35.6 \\
TSD & 21 & 60.1 & 42.1 \\
Reverse-KL & 21 & 60.2 & 34.8 \\
Forward-KL & 21 & 60.3 & 31.1 \\
EOPD & 21 & 60.2 & 34.1 \\
SCS-OPD & 21 & 60.2 & 37.5 \\
\midrule
GRPO & 42 & 60.2 & 33.6 \\
TSD & 42 & 60.1 & 34.3 \\
Reverse-KL & 42 & 60.1 & 32.3 \\
Forward-KL & 42 & 60.2 & 31.1 \\
EOPD & 42 & 60.2 & 34.1 \\
SCS-OPD & 42 & 60.2 & 33.5 \\
\midrule
$F$-only & 17 & 60.2 & 35.4 \\
$F+\mathrm{All}\text{-}R$ & 17 & 60.1 & 32.3 \\
\bottomrule
\end{tabular}
\end{table}

{On these non-mathematical capability diagnostics, SCS-OPD scores 60.2 on MMLU at all three seeds, within the narrow 60.1--60.3 range across the reported Qwen3 methods. Its HumanEval scores are higher than Reverse-KL at all three seeds and its three-seed mean (35.5) is above those of Reverse-KL (33.1) and EOPD (33.9). It does not outperform every method at every seed: TSD reaches 42.1 at seed 21. In the controlled $F/R$ ablation, SCS-OPD matches $F$-only on MMLU and HumanEval and improves over All-$R$ on HumanEval. Overall, these diagnostics show no systematic loss relative to the principal OPD baselines, but do not establish universal capability gains.}

\subsection{Second Teacher--Student Configuration}
\label{app:second_pair}

Table~\ref{tab:appendix_deepseek} reports the four methods evaluated with seed 17 in the second teacher--student configuration. The student is DeepSeek-R1-Distill-Qwen-1.5B and the teacher is a 7B model. This comparison changes the teacher--student configuration and student training provenance; it is not a comparison across unrelated backbone architectures.

\begin{table}[!htbp]
\centering
\scriptsize
\caption{
Complete mathematical and additional capability results for the second teacher--student configuration, seed 17.
Scores are percentages; bold indicates the best value, including ties.
}
\label{tab:appendix_deepseek}
\resizebox{\linewidth}{!}{
\begin{tabular}{lcccccc}
\toprule
Method & AIME24 & AIME25 & AMC23 & MATH500 & MMLU & HE \\
\midrule
EOPD & 27.1 & 22.1 & 71.0 & 83.4 & \textbf{37.5} & \textbf{3.0} \\
TSD & \textbf{30.4} & 22.1 & 73.0 & 83.7 & \textbf{37.5} & 1.8 \\
Reverse-KL & 28.9 & 25.6 & 73.5 & 83.8 & 37.4 & 1.8 \\
SCS-OPD & 29.6 & \textbf{27.1} & \textbf{75.0} & \textbf{85.8} & \textbf{37.5} & 1.8 \\
\bottomrule
\end{tabular}
}

\end{table}

SCS-OPD leads three of the four mathematical benchmarks. These results provide an additional model-configuration check of the mathematical gains observed with Qwen3.

The additional capability scores remain separate from that conclusion. SCS-OPD matches EOPD and TSD on MMLU at 37.5 and matches TSD and Reverse-KL on HumanEval at 1.8; EOPD is higher on HumanEval at 3.0. With a single reported seed, this second configuration establishes an additional empirical instance rather than the same level of seed coverage as the primary comparison.

\section{Training and Evaluation Details}
\label{app:implementation_details}

\subsection{Training Framework}
\label{app:framework}

All experiments are implemented using MindSpeed-MM. On-policy distillation and GRPO are implemented on top of verl. Unless otherwise specified, compared methods use the same student initialization, teacher model, training prompts, rollout configuration, and evaluation definitions. The primary experiments use eight Ascend NPUs.

\subsection{Primary Qwen3 Configuration}
\label{app:primary_training}

\begin{table}[!htbp]
\centering
\small
\caption{Training configuration for the primary Qwen3 SCS-OPD experiments.}
\label{tab:appendix_main_hparams}
\begin{tabular}{ll}
\toprule
Configuration & Value \\
\midrule
Student & Qwen3-1.7B \\
Teacher & Qwen3-4B-Non-Thinking-RL-Math \\
Reported seeds & 17 / 21 / 42 \\
Hardware & 8 Ascend NPUs \\
\midrule
Distillation loss & \texttt{s2sm\_token\_fr\_topk} \\
Rollout main objective & $F$ \\
Main distillation coefficient & 0.5 \\
Auxiliary objective & $F+\beta A R$ \\
Residual coefficient $\beta$ & 1.0 \\
Residual selector & optimizer-matched $FR$ vs.\ $F$ trial \\
Gate behavior & strict selection; entropy gate disabled \\
\midrule
Actor optimizer & AdamW \\
Actor learning rate & $1\times10^{-6}$ \\
Auxiliary optimizer & AdamW (persistent) \\
Auxiliary learning rate & $1\times10^{-6}$ \\
Weight decay & 0.01 \\
\midrule
Training batch size & 24 \\
Mini-batch size & 12 \\
Micro-batch per NPU & 1 \\
Rollouts per prompt & 2 \\
Teacher candidate support & Top-$64$ \\
\midrule
Token grouping & \texttt{lexsubcon} \\
Casefold / synonym component cap & 4 / 2 tokens \\
Minimum alphanumeric length & 3 \\
Additional KL / policy-gradient loss & disabled / disabled \\
\bottomrule
\end{tabular}
\end{table}

The actor and auxiliary AdamW optimizers maintain separate persistent states. Trial branches begin from the same saved parameters and auxiliary optimizer state and are fully restored after evaluation. Only the committed auxiliary update advances the stored auxiliary moments and counters. No learned auxiliary selector is used.

\subsection{Measured Training Overhead}
\label{app:training_overhead}

Table~\ref{tab:scs_timing} reports the measured wall-clock breakdown per SCS-OPD step. The rollout and main-update path takes 207 seconds. Parallel gating trials add 15 seconds and the auxiliary commit adds 17 seconds, yielding 239 seconds in total. Thus, trials plus commit add 32 seconds (15.5\%) relative to the rollout-plus-main-update path. In the controlled $F$-only, All-$R$, and SCS-OPD comparisons, the auxiliary commit is a shared formal update; the selection-specific increment is the 15-second trial stage.

\begin{table}[!htbp]
\centering
\small
\setlength{\tabcolsep}{6pt}
\caption{Wall-clock time per SCS-OPD step. Shares use the full 239-second step as the denominator.}
\label{tab:scs_timing}
\begin{tabular}{@{}lrr@{}}
\toprule
Training stage & Seconds/step & Share of step \\
\midrule
Rollout & 192 & 80.3\% \\
Main update & 15 & 6.3\% \\
Gating trials & 15 & 6.3\% \\
Auxiliary commit & 17 & 7.1\% \\
\textbf{Total} & \textbf{239} & \textbf{100\%} \\
\bottomrule
\end{tabular}
\end{table}

\subsection{Second Teacher--Student Configuration}
\label{app:second_training}

The second configuration uses DeepSeek-R1-Distill-Qwen-1.5B as the student and {DeepSeek-R1-Distill-Qwen-7B as teacher}, with seed 17, $\beta=1.0$, and eight Ascend NPUs. It uses the same selective SCS-OPD formulation as the primary configuration. Configuration-specific implementation details that do not alter the objective are kept separate from the scientific comparison.

\subsection{Generation Configuration}
\label{app:generation}

\begin{table}[!htbp]
\centering
\small
\caption{Generation configuration for mathematical reasoning benchmarks.}
\label{tab:appendix_generation}
\begin{tabular}{ll}
\toprule
Configuration & Value \\
\midrule
Temperature & 1.0 \\
Top-$p$ & 0.95 \\
Top-$k$ & $-1$ \\
Maximum generation length & 40,960 tokens \\
Generation seed & rollout ID \\
Math grader & MathVerify \\
Regrading & without regeneration \\
Hardware & 8 Ascend NPUs per job \\
\bottomrule
\end{tabular}
\end{table}

\subsection{Benchmark Evaluation Protocol}
\label{app:evaluation_protocol}

\begin{table}[!htbp]
\centering
\small
\caption{Evaluation protocols used throughout the paper.}
\label{tab:appendix_eval_protocol}
\begin{tabular}{ll}
\toprule
Benchmark & Protocol \\
\midrule
AIME24 & Avg@8 \\
AIME25 & Avg@8 \\
AMC23 & Avg@5 \\
MATH500 & Avg@5 \\
MMLU & 5-shot log-likelihood \\
HumanEval & 0-shot pass@1 \\
\bottomrule
\end{tabular}
\end{table}

For a benchmark with $N$ problems and $k$ sampled responses per problem,
\begin{equation}
\mathrm{Avg@}k
=
\frac{1}{Nk}
\sum_{i=1}^{N}
\sum_{j=1}^{k}
\mathbb{I}[y_{ij}\text{ is correct}].
\end{equation}
AIME24/25 use eight sampled responses per problem; AMC23/MATH500 use five. Mathematical responses are regraded using MathVerify without regeneration. MMLU follows the lm-evaluation-harness 5-shot log-likelihood protocol. HumanEval is evaluated zero-shot using pass@1 with code execution enabled through \texttt{--confirm\_run\_unsafe\_code}.

\section{Mechanistic Probe Details}
\label{app:mechanism_details}

\subsection{Semantic Grouping Audit}
\label{app:semantic_audit}

We conduct an AI-assisted automated audit of 500 sampled merge events from the semantic grouping procedure.

\subsection{Structure of Intra-Category Supervision}

The structural analysis contains 363,361 valid response positions, of which
304,980 satisfy the eligibility criterion used for the $F/R$ analysis.

Among valid positions, 16.07\% contain only singleton categories.
Positions whose maximum category size equals two account for 39.70\%,
those with maximum size three account for 20.44\%, and those with maximum
size at least four account for 23.80\%.

On eligible positions, the mean values of the decomposed objectives are

\begin{equation}
\mathbb{E}[F]=0.4900,
\qquad
\mathbb{E}[R]=0.004447.
\end{equation}

Only 34.1\% of eligible positions have non-zero $R$.
Despite this sparsity, the non-zero intra-category signal is highly
concentrated:
the top 1\%, 5\%, and 10\% of eligible positions ranked by $R$ account
for 83.7\%, 97.5\%, and 99.2\% of the total intra-category loss contribution,
respectively.

\subsection{Semantic-Preserving Perturbation}

To isolate sensitivity to within-category token allocation, we perturb token
probabilities while preserving category-level masses.

For the reverse-rank intervention, 304,980 eligible positions are
perturbable.
The maximum absolute deviation in category mass after perturbation is

\begin{equation}
\max_c |Q'_c-Q_c|
=
2.331\times10^{-15}.
\end{equation}

Singleton categories remain unchanged.

Under this intervention,

\begin{equation}
\mathbb{E}[|\Delta F|]
=
4.968\times10^{-19},
\end{equation}

whereas

\begin{equation}
\mathbb{E}[|\Delta R|]
=
\mathbb{E}[|\Delta \mathrm{KL}|]
=
2.833.
\end{equation}

Here, KL refers to the teacher-top-64 conditional reverse-KL on the normalized
teacher support rather than a full-vocabulary KL.

The same qualitative pattern holds under random within-category
permutations with seeds 17, 29, and 43. These are perturbation seeds,
not the training seeds used in the benchmark tables.

\subsection{Gradient Sensitivity Probe}

The gradient probe uses 128 prompts, with up to four positions sampled from
each prompt.
Statistics are aggregated at the prompt level.
Gradients are measured with respect to the final attention output projection.

For the category-level objective $F$, the mean gradient-direction change is

\begin{equation}
1-\cos(g,g')
=
3.306\times10^{-8}.
\end{equation}

For token-level Reverse-KL, the corresponding mean is

\begin{equation}
1-\cos(g,g')
=
0.4581.
\end{equation}

The relative gradient change

\begin{equation}
\frac{\|g-g'\|_2}
{\|g\|_2+\epsilon},
\qquad
\epsilon=10^{-12},
\end{equation}

has median approximately $3.40$ for Reverse-KL, whereas the category-level
objective remains effectively invariant.

\subsection{Local Update Landscape}

We evaluate 7,556 local candidate interventions using auxiliary update scale
$\eta=3\times10^{-4}$.

Among the 450 candidates satisfying $\Delta R<0$,

\begin{itemize}
    \item 44.4\% also satisfy $\Delta F<0$;
    \item 17.1\% have $|\Delta F|\leq10^{-12}$;
    \item 38.4\% satisfy $\Delta F>0$.
\end{itemize}

Thus, reducing intra-category discrepancy does not imply improvement of the
category-level objective.

\subsection{Selected, Random, and Rejected Updates}

For the equal-count Selected/Random/Rejected analysis, each group contains
277 candidate updates drawn from 163 prompts.

Compatibility is defined as

\begin{equation}
\Delta R<0
\quad\land\quad
\Delta F\leq0.
\end{equation}

Table~\ref{tab:appendix_gate_compatibility} reports the observed compatibility rates.

\begin{table}[!htbp]
\centering
\small
\caption{
Compatibility of Selected, Random, and Rejected intra-category updates.
}
\label{tab:appendix_gate_compatibility}
\begin{tabular}{lc}
\toprule
Update group & Compatibility rate \\
\midrule
Selected & 100.0\% \\
Random & 9.7\% \\
Rejected & 0.0\% \\
\bottomrule
\end{tabular}
\end{table}

Selected updates also exhibit larger initial intra-category losses and larger
update magnitudes than Random and Rejected updates.
Accordingly, this diagnostic supports the conclusion that the gate
\emph{preferentially selects compatible updates} from the observed candidate
landscape.
It does not establish superiority under perfectly magnitude-matched
interventions.

\section{Baseline Comparison Protocol}
\label{app:baselines}

To make the comparison controlled, the distillation baselines use the same
primary student initialization, teacher model, training prompts, and
evaluation definitions whenever applicable.

The primary comparison includes Reverse-KL, Forward-KL, EOPD, TSD, GRPO,
and SCS-OPD.

The Reverse-KL objective is

\begin{equation}
D_{\mathrm{KL}}
\left(
p_{\theta}\|q
\right),
\end{equation}

where $p_{\theta}$ is the student distribution and $q$ is the teacher
distribution.

The Forward-KL objective is

\begin{equation}
D_{\mathrm{KL}}
\left(
q\|p_{\theta}
\right).
\end{equation}

EOPD, TSD, and GRPO are evaluated under the same benchmark definitions and
the common-seed reporting protocol used for SCS-OPD.
Method-specific algorithmic differences are retained rather than being
replaced by a shared distillation loss.


\section{Extended Background and Related Work}
\label{app:extended_background}

\subsection{Additional Related Work}
\label{app:extended_related_work}

\paragraph{Knowledge distillation and student-generated trajectories.}
Knowledge distillation transfers predictive information from a teacher to a student through soft supervision~\citep{hinton2015distilling}. Sequence-level distillation trains students on teacher-generated outputs~\citep{kim2016sequence}, while learner-induced states have long been studied in imitation learning through methods such as DAgger~\citep{ross2011reduction}. In language modeling, Generalized Knowledge Distillation (GKD) incorporates student-generated trajectories and supports multiple teacher--student divergence objectives~\citep{agarwal2024onpolicydistillationlanguagemodels}. MiniLLM develops reverse-KL-based optimization for autoregressive language-model distillation~\citep{gu2024minillm}, and Speculative Knowledge Distillation interleaves student generation with teacher corrections~\citep{xu2025speculative}. These approaches establish the importance of \emph{where} supervision is applied; our work asks how supervision should be structured among semantically related candidates at a fixed student-generated context.

\paragraph{Adaptive supervision in OPD.}
Recent work adapts the divergence or the allocation of teacher supervision according to uncertainty, reliability, or trajectory-level signals. DistiLLM combines skew KL objectives with adaptive reuse of student-generated responses~\citep{ko2024distillm}, while DistiLLM-2 uses a contrastive formulation over teacher- and student-generated responses~\citep{ko2025distillm2}. EOPD supplements reverse KL with forward KL according to teacher entropy~\citep{jin2026entropyawareonpolicydistillationlanguage}; SEAD adapts supervision using teacher--student entropy~\citep{lee2026sead}; AOPD distinguishes positive- and non-positive-advantage tokens~\citep{jia2026asymmetric}; and Trust Region OPD, Importance-Weighted OPD, and TIP adapt supervision using reliability, accumulated discrepancy, or token importance~\citep{xing2026trust,xie2026position,xu2026tiptokenimportanceonpolicy}. These methods motivate selective supervision, but their selection signals operate primarily at the token or trajectory level. SCS-OPD instead decomposes the supervision associated with a candidate set into category-level and within-category components.

\paragraph{Semantic aggregation and structured distillation.}
Semantic aggregation has been used to distinguish uncertainty about meaning from variation in surface realization. Semantic Entropy groups equivalent generations before uncertainty estimation~\citep{kuhn2023semantic}; Claim Conditioned Probability reduces sensitivity to claim selection and surface-form variation~\citep{fadeeva-etal-2024-fact}; and Semantic Token Clustering constructs token groups for efficient uncertainty quantification~\citep{cao-etal-2026-semantic}. Structured distillation has also considered alternative partitions of supervision: Decoupled Knowledge Distillation separates target- and non-target-class components~\citep{zhao2022decoupled}, while Universal Logit Distillation addresses distribution matching across different tokenizers~\citep{boizard2025crosstokenizerdistillationuniversallogit}. Our partition instead concerns semantic relations among candidates in a shared support and is used to control optimization, not only to estimate uncertainty.

\paragraph{Auxiliary supervision and gradient compatibility.}
The usefulness of an auxiliary signal depends on how its update interacts with the primary objective. GradNorm balances objectives through gradient magnitudes~\citep{chen2018gradnorm}; gradient-similarity weighting adapts auxiliary supervision according to first-order compatibility~\citep{du2018adapting}; Learning to Reweight Examples uses a meta-objective to select example weights~\citep{ren2018learning}; and PCGrad, ATTITTUD, and Orthogonal Gradient Descent modify or decompose update directions to reduce interference~\citep{yu2020gradient,dery2021auxiliary,farajtabar2020orthogonal}. SCS-OPD follows the same broad principle---auxiliary information should be judged by its interaction with a primary objective---but uses an optimizer-matched finite-step comparison between category-only and category-plus-residual updates.

\subsection{OPD and Token-Level KL Background}
\label{app:opd_background}

\subsubsection{On-Policy Distillation}
\label{app:prelim_opd}

Let $p_\theta$ be the student and $q$ a frozen teacher sharing vocabulary $\mathcal{V}$. Given prompt $x$, the student generates $y=(y_1,\ldots,y_T)$. At position $t$, both models are evaluated on the student-generated prefix $s_t=(x,y_{<t})$. Let $d_{\bar{\theta}}$ denote the prefix distribution induced by the parameters used to collect the current rollouts. A direct distribution-matching OPD objective is
\begin{equation}
\mathcal{L}_{\mathrm{OPD}}(\theta;\bar{\theta})
=
\mathbb{E}_{s\sim d_{\bar{\theta}}}
\left[
\mathcal{D}\bigl(q(\cdot\mid s),p_\theta(\cdot\mid s)\bigr)
\right],
\label{eq:opd}
\end{equation}
where the rollout distribution is fixed during an optimization update and refreshed as training proceeds~\citep{agarwal2024onpolicydistillationlanguagemodels}.

\subsubsection{Token-Level KL Objectives}
\label{app:prelim_objectives}

At a fixed prefix, reverse and forward KL are
\begin{equation}
D_{\mathrm{KL}}(p_\theta\|q)
=
\sum_{v\in\mathcal{V}}p_v\log\frac{p_v}{q_v},
\qquad
D_{\mathrm{KL}}(q\|p_\theta)
=
\sum_{v\in\mathcal{V}}q_v\log\frac{q_v}{p_v}.
\label{eq:kl_directions}
\end{equation}
Reverse KL weights discrepancies by the student distribution and can favor mode concentration under restricted model families, whereas forward KL weights them by the teacher distribution and encourages coverage of teacher-supported alternatives~\citep{gu2024minillm}. The two divergences differ in optimization behavior but neither represents semantic equivalence between distinct vocabulary items. We therefore include both directions as baselines and treat supervision granularity as a separate design dimension.

\section{{Additional controlled comparisons}}

\label{app:selection_controls}

\subsection{{Training-seed variability}}

{We evaluate seeds 17, 21, and 42 under the same benchmark protocols. Table~\ref{tab:scs_seed_means} gives the mean and 95\% interval across training seeds. On MATH500, the paired gains over All-$R$ are approximately 1.1, 0.8, and 1.0 percentage points from the reported single-seed scores.}

\begin{table}[!htbp]
\centering
\footnotesize
\setlength{\tabcolsep}{3.0pt}
\caption{{Qwen3 mathematical reasoning. Entries are three-seed means [95\% CI] in percent for seeds 17, 21, and 42. Controlled variants use full grouping and $\beta=1$ when residuals are included.}}
\label{tab:scs_seed_means}
\begin{tabular}{@{}lcccc@{}}
\toprule
Method & AIME24 & AIME25 & AMC23 & MATH500 \\
\midrule
Reverse-KL & 52.78 [46.80, 58.75] & 41.25 [37.52, 44.98] & 88.67 [82.29, 95.04] & 91.12 [90.27, 91.97] \\
EOPD & 52.36 [48.18, 56.54] & 40.97 [32.17, 49.78] & 87.83 [81.71, 93.96] & 90.89 [88.79, 92.99] \\
\midrule
$F$-only & 53.19 [50.03, 56.36] & 39.86 [34.97, 44.75] & 86.83 [84.94, 88.73] & 91.00 [90.50, 91.50] \\
$F+\mathrm{All}\text{-}R$ & 54.86 [50.94, 58.78] & 40.42 [36.28, 44.56] & 88.83 [85.04, 92.63] & 91.73 [91.16, 92.31] \\
Top-1 & 54.72 [53.14, 56.30] & 41.11 [36.93, 45.29] & 88.50 [86.35, 90.65] & 92.09 [91.42, 92.77] \\
Top-2 & 55.42 [53.62, 57.21] & 41.11 [35.41, 46.81] & 89.83 [85.47, 94.20] & 92.40 [91.90, 92.90] \\
SCS-OPD & \textbf{55.56 [52.95, 58.16]} & \textbf{41.67 [35.46, 47.88]} & \textbf{90.00 [86.71, 93.29]} & \textbf{92.69 [91.95, 93.44]} \\
\midrule
\multicolumn{5}{@{}l}{Paired MATH500 gain from published one-decimal seed scores (pp)} \\
\multicolumn{3}{@{}l}{SCS minus All-$R$, approximate 95\% $t$ CI} &
\multicolumn{2}{r@{}}{$+0.97$ [$+0.59$, $+1.35$]} \\
\bottomrule
\end{tabular}
\end{table}

\subsection{{Grouping and residual selection}}

{Table~\ref{tab:scs_rule_scores} gives the three-seed means and intervals underlying Figure~\ref{fig:grouping_controls}. Table~\ref{tab:scs_rule_loss} reports the mean change after a joint update under each partition's own category loss.}

The grouping controls use the same auxiliary packs and one formal auxiliary update per step. Every pack contributes $F$. All-$R$ includes every within-category residual; Top-1 and Top-2 commit a fixed number of residuals ranked by trial gain; SCS commits a residual only when its trial lowers the post-update category loss relative to the $F$-only trial. Under Base (exact forms and complete numerals), SCS-OPD exceeds All-$R$ on three of four benchmarks, while All-$R$ is higher on MATH500 by 0.17 points. Under Full grouping, SCS-OPD leads All-$R$ on MATH500 by 0.96 points. Across the four partitions, SCS-OPD leads All-$R$ in 15 of 16 benchmark--grouping comparisons. Table~\ref{tab:scs_rule_loss} separately reports the mean category-loss reduction after a joint update for each partition.

\begin{table}[!htbp]
\centering
\footnotesize
\setlength{\tabcolsep}{2.25pt}
\caption{{Grouping rules and residual policies. Entries are three-seed means [95\% CI] in percent. Avg. is the unweighted mean of the four benchmark means. Bold marks the highest value within each rule set, including ties.}}
\label{tab:scs_rule_scores}
\begin{tabular}{@{}lccccc@{}}
\toprule
Method & AIME24 & AIME25 & AMC23 & MATH500 & Avg. \\
\midrule
\multicolumn{6}{@{}l}{\emph{Base (exact form and complete numeral)}} \\
$F$-only & 51.94 [44.90, 58.99] & 39.72 [32.38, 47.07] & 85.33 [80.31, 90.35] & 90.91 [90.60, 91.21] & 66.97 \\
All-$R$ & 54.58 [46.30, 62.86] & 40.00 [38.96, 41.04] & 88.00 [85.52, 90.48] & \textbf{92.01 [89.62, 94.41]} & 68.65 \\
SCS-OPD & \textbf{55.42 [46.57, 64.26]} & \textbf{41.25 [39.46, 43.04]} & \textbf{89.00 [87.76, 90.24]} & 91.84 [90.50, 93.18] & \textbf{69.38} \\
\midrule
\multicolumn{6}{@{}l}{\emph{Base + casefold}} \\
$F$-only & 54.31 [48.99, 59.62] & 39.58 [36.48, 42.69] & 85.00 [80.70, 89.30] & 91.11 [90.86, 91.36] & 67.50 \\
All-$R$ & 52.64 [48.46, 56.82] & 41.11 [36.22, 46.00] & 86.67 [81.96, 91.37] & 91.64 [90.85, 92.43] & 68.02 \\
SCS-OPD & \textbf{55.00 [49.24, 60.76]} & \textbf{41.67 [38.93, 44.41]} & \textbf{89.50 [87.35, 91.65]} & \textbf{91.92 [91.22, 92.62]} & \textbf{69.52} \\
\midrule
\multicolumn{6}{@{}l}{\emph{Base + WordNet}} \\
$F$-only & 52.92 [51.88, 53.95] & \textbf{41.25 [33.17, 49.33]} & 84.83 [79.66, 90.00] & 90.97 [89.32, 92.63] & 67.49 \\
All-$R$ & 52.92 [49.18, 56.65] & 38.89 [34.11, 43.67] & 88.83 [85.71, 91.96] & 91.95 [89.23, 94.66] & 68.15 \\
SCS-OPD & \textbf{55.83 [49.37, 62.30]} & \textbf{41.25 [37.52, 44.98]} & \textbf{89.00 [84.52, 93.48]} & \textbf{92.21 [90.86, 93.57]} & \textbf{69.57} \\
\midrule
\multicolumn{6}{@{}l}{\emph{Full (base + casefold + WordNet)}} \\
$F$-only & 53.19 [50.03, 56.36] & 39.86 [34.97, 44.75] & 86.83 [84.94, 88.73] & 91.00 [90.50, 91.50] & 67.72 \\
All-$R$ & 54.86 [50.94, 58.78] & 40.42 [36.28, 44.56] & 88.83 [85.04, 92.63] & 91.73 [91.16, 92.31] & 68.96 \\
SCS-OPD & \textbf{55.56 [52.95, 58.16]} & \textbf{41.67 [35.46, 47.88]} & \textbf{90.00 [86.71, 93.29]} & \textbf{92.69 [91.95, 93.44]} & \textbf{69.98} \\
\bottomrule
\end{tabular}
\end{table}

\begin{table}[!htbp]
\centering
\small
\setlength{\tabcolsep}{6pt}
\caption{{Mean reduction in the category loss for a joint update, averaged over 100 steps.}}
\label{tab:scs_rule_loss}
\begin{tabular}{@{}lr@{}}
\toprule
Grouping rules & $F_{\rm before}-F_{\rm after}$ \\
\midrule
Base & $9.345\times10^{-3}$ \\
Base + casefold & $5.198\times10^{-3}$ \\
Base + WordNet & $5.245\times10^{-3}$ \\
Full & $3.765\times10^{-3}$ \\
\bottomrule
\end{tabular}
\end{table}

\subsection{{Gate margin}}

\begin{figure}[!htbp]
\centering
\includegraphics[draft=false,width=\linewidth]{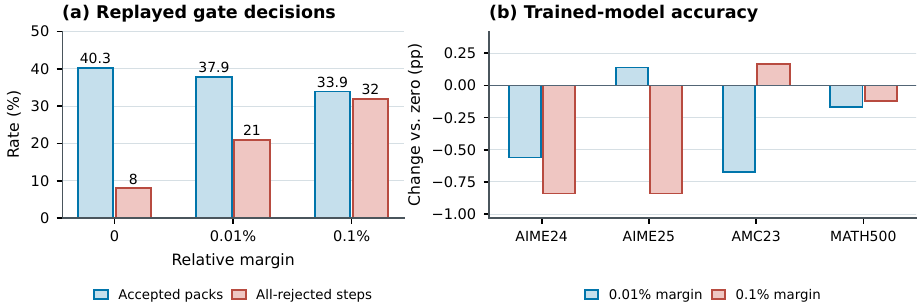}
\caption{{We apply each relative margin to the recorded trials in (a), counting acceptance per pack and full rejection per step. In (b) we compare models trained at each margin against the zero-margin three-seed mean on the same task.}}
\label{fig:gate_margin}
\end{figure}

{We first replay stricter thresholds on the recorded pack trials. Increasing the relative margin from zero to 0.1\% reduces acceptance from 40.3\% to 33.9\% and raises the fraction of all-rejected steps from 8\% to 32\%. When we train separate models at those margins, the largest margin changes AIME24 by $-0.84$ and AMC23 by $+0.17$ points; we therefore retain zero as the default.}

\begin{table}[!htbp]
\centering
\small
\setlength{\tabcolsep}{4.0pt}
\caption{{Relative gate margins. Decision rates use the recorded trials. Benchmark scores are means over training seeds 17, 21, and 42 (\%).}}
\label{tab:scs_margins}
\begin{tabular}{@{}lcccc@{}}
\toprule
Relative margin & AIME24 & AIME25 & AMC23 & MATH500 \\
\midrule
0 & \textbf{55.56} & 41.67 & 90.00 & \textbf{92.69} \\
0.01\% & 55.00 & \textbf{41.81} & 89.33 & 92.52 \\
0.1\% & 54.72 & 40.83 & \textbf{90.17} & 92.57 \\
\midrule
\multicolumn{1}{@{}l}{Relative margin} & Accepted & Rejected & \multicolumn{2}{c@{}}{All-rejected steps} \\
0 & 40.3\% & 59.7\%  & \multicolumn{2}{c@{}}{8\%} \\
0.01\% & 37.9\% & 62.1\%  & \multicolumn{2}{c@{}}{21\%} \\
0.1\% & 33.9\% & 66.1\%  & \multicolumn{2}{c@{}}{32\%} \\
\bottomrule
\end{tabular}
\end{table}

\end{document}